\documentclass[conference]{IEEEtran}
\IEEEoverridecommandlockouts

\usepackage{cite}
\usepackage{amsmath,amssymb,amsfonts}
\usepackage{algorithmic}
\usepackage{graphicx}
\usepackage{textcomp}
\usepackage{xcolor}
\usepackage{cuted}
\usepackage{subcaption}
\usepackage{caption}
\usepackage{array}
\usepackage{float}

\def\BibTeX{{\rm B\kern-.05em{\sc i\kern-.025em b}\kern-.08em
    T\kern-.1667em\lower.7ex\hbox{E}\kern-.125emX}}

\begin{document}

\title{A Multi-Modal Approach to 3D Shape Classification: Fusing PointNet and Multi-View Convolutional Neural Networks}

\author{%
\IEEEauthorblockN{Uppina Ameya}
\IEEEauthorblockA{%
\textit{G2502774K}\\
\textit{Nanyang Technological University} \\
Singapore\\
ameya004@e.ntu.edu.sg}
}

\maketitle

\begin{abstract}
The classification of 3D objects remains a foundational challenge in computer vision, traditionally approached through single-modality representations such as native point clouds or view-based 2D projections. However, single-modality approaches possess inherent structural limitations. 3D-only methods, preserve precise spatial geometry, but often struggle with sparse data and high computational cost. Conversely, 2D-only approaches provide rich visual textures and work well with standard neural networks, but lack global depth perception and are highly sensitive to self-occlusion.\\
\\
This report presents a hybrid deep learning framework designed to mitigate these drawbacks by integrating both spatial and visual streams. Our architecture employs a dual-stream design: a PointNet-based branch to extract global spatial features from raw point sets and a Multi-view Convolutional Neural Network (MVCNN) branch, utilizing a pretrained ResNet-18 backbone, to capture visual silhouettes from twelve canonical viewpoints. These features are unified through a late-fusion mechanism, creating a comprehensive 1536-dimensional descriptor that represents both the physical form and visual appearance of an object.\\

Evaluated on the ModelNet40 benchmark, the proposed hybrid model achieves a Top-1 Accuracy of 91.05\%, demonstrating a significant improvement over single-modality baselines. Furthermore, the model exhibits strong retrieval stability, evidenced by a mean Average Precision (mAP) of 91.78\% that remains consistent across structurally diverse categories. Our results suggest that the fusion of spatial and visual features provides a more resilient representation for 3D understanding, effectively resolving the ambiguities that typically compromise single-modality systems.
\end{abstract}


\section{Introduction}
The rapid advancement of autonomous systems, robotics, and augmented reality has increased the need for accurate 3D object understanding. Unlike traditional 2D images, which are limited to a single planar view, 3D data provides a complete representation of an object's volume and complex geometry. However, extracting useful features from 3D data remains difficult because it lacks a standard, regular grid format. Most current research has focused on two main approaches: native 3D point clouds and multi-view 2D projections. Although both have significantly improved the field, each has inherent limitations that reduce its reliability when used alone.\\

Point clouds, popularised by the PointNet architecture (Qi et al., 2017)\cite{qi2017pointnet}, offer a computationally efficient and direct method for processing raw 3D coordinates. These models are highly valued for their permutation invariance and lightweight memory footprint; however, point sets are inherently sparse. In low-resolution scans or complex shapes, point clouds often lack the connectivity information needed to distinguish fine surface details, leading to structural ambiguity. In contrast, multi-view approaches such as MVCNN (Su et al., 2015)\cite{su2015mvcnn} convert 3D shapes into a set of 2D rendered silhouettes. This allows the model to leverage highly optimised convolutional neural networks, such as ResNet, which excel at capturing high-resolution visual textures and boundary contours. However, these models effectively flatten the 3D space, losing explicit depth information. Such 2D-only models are also sensitive to self-occlusion, where one part of an object hides another from a specific viewpoint, preventing a complete understanding of the object's physical orientation in 3D space.\\

To address both these limitations, this research proposes a hybrid fusion framework that treats 3D classification as a multi-modal integration task. By combining the spatial-geometric precision of a PointNet-based stream with the visual-textural richness of a multi-view ResNet-18 backbone, the architecture creates a robust feature descriptor. The core idea of this integrated approach is that a hybrid representation can resolve the failures of individual streams. For example, when a point cloud is too sparse to identify a specific category such as a "Flowerpot," the corresponding 2D silhouettes provide the necessary edge information to distinguish it from a "Vase." The main contributions of this work include the design of a dual-stream encoder that synchronises 1024 spatial and 512 visual features, the implementation of a late-fusion concatenation strategy that produces a unified 1536-dimensional latent representation, and a thorough empirical validation using the ModelNet40 dataset. The results, showing a Top-1 Accuracy of 91.05\%, and a retrieval mAP of 91.78\% demonstrate that the fusion of spatial and visual features provides a more resilient representation for 3D understanding than single-modality baselines.

\section{Related Work}
The field of 3D shape recognition has evolved through several distinct paradigms, primarily defined by how geometric data is represented for neural processing. Early research relied heavily on handcrafted descriptors designed to capture specific geometric properties, such as surface normals or curvatures. A significant advancement in this area was the introduction of rotation-invariant spherical harmonic representations by Kazhdan et al. (2003) \cite{kazhdan2003rotation}, which addressed the limitations of canonical alignment by providing a more compact and robust descriptor for shape matching. While these methods provided foundational geometric invariance, they often struggled to generalise across diverse object categories due to their limited representational power.\\

With the advent of deep learning, researchers initially attempted to adapt successful 2D convolutional neural networks (CNNs) to 3D space using volumetric grids. Wu et al. (2015) introduced 3D ShapeNets\cite{wu2015shapenets}, which used convolutional deep belief networks trained on binary voxel occupancy to learn distributions of 3D shapes. However, volumetric representations are fundamentally constrained by their cubic complexity. As resolution increases, memory and computational costs grow cubically. This often forces models to operate on low-resolution grids (e.g., $30 \times 30 \times 30$) that obscure fine geometric details.\\

A significant shift occurred with the introduction of PointNet by Qi et al. (2017)\cite{qi2017pointnet}, which pioneered the direct processing of raw point clouds. By using shared multi-layer perceptrons and symmetric max-pooling functions, PointNet achieved permutation invariance and high computational efficiency. While PointNet is robust to input corruption and missing data, it can struggle to capture the fine-grained visual features available in rendered silhouettes.\\

Parallel to point-based research, the Multi-view Convolutional Neural Network (MVCNN) proposed by Su et al. (2015)\cite{su2015mvcnn} demonstrated that 3D shapes could be effectively recognised through a collection of 2D rendered views. By passing multiple views through a shared CNN and aggregating features via a view-pooling layer, MVCNN leveraged the rich textural and boundary information present in high-resolution images. This approach allowed the use of transfer learning from large 2D image databases such as ImageNet, which remains a key advantage over native 3D methods.\\

This project builds upon these foundations by implementing a feature-fusion hybrid architecture. Unlike previous single-modality approaches, our work seeks to mitigate the sparsity issues of point clouds by supplementing them with the visual density of multi-view projections, drawing inspiration from the complementary strengths identified in both Qi et al. (2017)\cite{qi2017pointnet} and Su et al. (2015)\cite{su2015mvcnn}.

\section{Method}
The proposed framework architecture is structured as a dual-stream encoder designed to extract complementary features from 3D point clouds and 2D multi-view silhouettes. The methodology encompasses three primary phases: data acquisition and preprocessing, independent feature extraction through specialized encoders, and a feature-fusion classification mechanism.

\subsection{Data Acquisition and Preprocessing}
The system uses the ModelNet40\cite{modelnet40} dataset, which provides a collection of synthetic CAD models across 40 distinct categories The dataset comprises a total of 12,311 3D objects provided in .off file format. The preprocessing pipeline for the 3D dataset involves loading raw CAD meshes, which consist of vertices and faces of varying densities, using the trimesh library\cite{trimesh} to ensure uniform input. To represent the overall shape of the object, 1,024 points are sampled from the surface. The mesh is then centered at the origin by subtracting the mean and sampling the furthest points from the origin. To increase model robustness, data augmentation is applied through unit-sphere scaling (dividing all points by the distance of the farthest point from the origin), random rotation around the Z-axis, random scaling in the range of (0.8, 1.25), and random Gaussian jittering with a clip of 0.05.\\

The 2D dataset is generated by rendering silhouettes from the 3D mesh using the pyrender library\cite{pyrender}, ensuring the meshes remain centred around the origin. To ensure the object is captured from a complete 360-degree perspective, 12 views are captured per object, resulting in a total visual dataset of 147,732 .png files. These images are rendered from virtual cameras positioned at fixed angular intervals of $2\pi/12$ at a specific distance and height, where a camera pose matrix is calculated for every view to force the camera to look directly at the origin.\\

Mathematically, the position of each camera $(x_c, y_c, z_c)$ is determined using spherical coordinates, where the radius $r$ and height $h$ remain constant, and the azimuthal angle $\theta$ varies. For the $n^{th}$ view, where $n \in \{0, \ldots, 11\}$, the horizontal angle is defined as $\theta_n = n \cdot \frac{2\pi}{12}$. The spatial coordinates of the camera are calculated as:

\[x_c = r \cdot \cos(\theta_n)\]
\[y_c = r \cdot \sin(\theta_n)\]
\[z_c = h\]

Calculating the camera pose matrix involves defining a forward vector $f$ that points from the camera position to the origin, a world-up vector $u$ (typically $[0, 0, 1]$), and a right vector $r$ computed via the cross-product $f \times u$. These vectors form the basis of the rotation matrix that forces the camera to maintain a consistent orientation toward the mesh centroid. The rendered images are then resized to $224 \times 224$ pixels and normalised around the ImageNet mean and standard deviation.\\

The integration of these modalities is managed by a custom HybridDataset class designed to fetch two distinct data modalities simultaneously for each unique object ID. This class ensures strict feature alignment by using an alphabetical and numerical sort of file paths so that a specific point cloud file is always paired with its corresponding multi-view image folder. Each batch returned by the DataLoader consists of a tuple containing the point cloud with shape $(B, 1024, 3)$, an image stack with shape $(B, 12, 3, 224, 224)$ (where B is the batch size) and the label values within in range of 0 to 39 corresponding to the 40 object classes.

\begin{strip}
\centering
\includegraphics[width=0.65\textwidth]{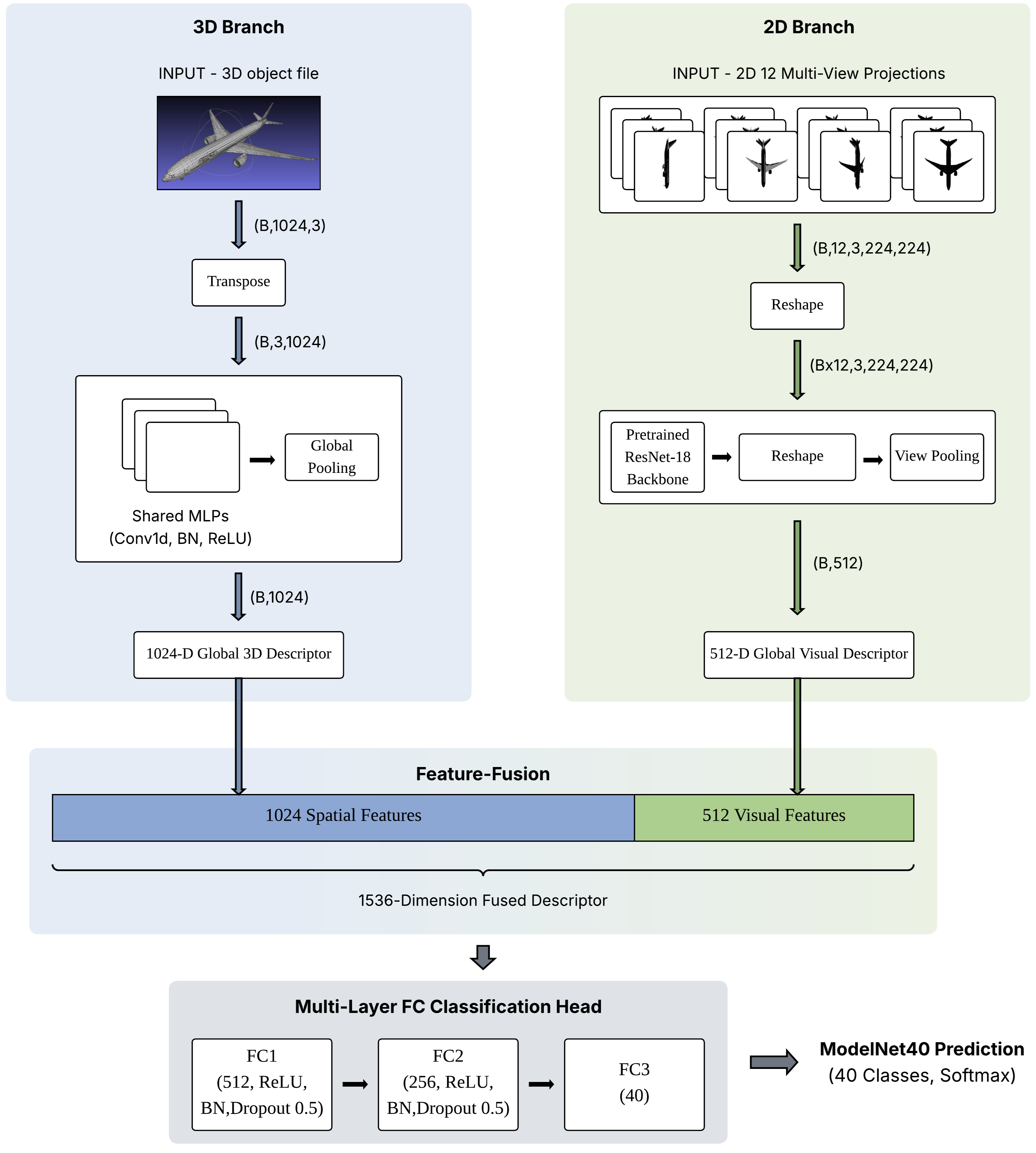}
\captionof{figure}{Proposed Model Architecture}
\label{fig:modelarch}
\end{strip}

\subsection{Dual-Stream Feature Extraction}
The 3D branch implements a PointNet-based encoder to handle the irregular and unordered nature of point clouds. This stream uses a series of shared Multi-Layer Perceptrons (MLPs), implemented as 1D convolutional layers with a kernel size of 1. These layers transform the raw $(x, y, z)$ coordinates into a high-dimensional feature space, resulting in a 1024-dimensional global descriptor. A symmetric max-pooling function is applied to maintain permutation invariance, ensuring the model's output remains consistent regardless of point ordering.\\

Simultaneously, the 2D branch uses a Multi-view Convolutional Neural Network (MVCNN) architecture. Each of the 12 views is processed through a ResNet-18 backbone. After the initial feature extraction, a view-pooling layer, using an element-wise maximum operation, aggregates the features from all 12 images into a single 512-dimensional visual descriptor. This pooling strategy allows the model to select the most relevant visual information from the most informative camera angles, effectively reducing the impact of self-occlusion.

\subsection{Feature-Fusions and Classification}
The final stage of the methodology involves a feature-fusion strategy where the 1024-dimensional spatial feature and the 512-dimensional visual feature are concatenated along the feature dimension. This produces a unified 1536-dimensional latent vector that captures both geometric structure and visual silhouette. This fused representation is passed through a multi-layer classifier consisting of three fully connected layers. To prevent overfitting and ensure robust generalization, batch normalization and a dropout probability of 0.5 are applied between these layers. The network ends with a 40-way softmax layer, mapping the fused features to the final object category probabilities.

\section{Experiments}
The experimental evaluation of the hybrid fusion model was conducted to determine the impact of multi-modal integration, data augmentation, and systematic optimisations on 3D object classification. This section details the computational environment, the training protocol, and a comparative analysis of six distinct model configurations.

\subsection{Experimental Setup}
All trials were conducted within a Kaggle-hosted environment using an NVIDIA Tesla P100 GPU with 16 GB of HBM2 VRAM. The host system provided 4 vCPU cores (Intel Xeon 2.0 GHz) and 32 GB of system RAM. The software implementation was built using the PyTorch framework, integrating pretrained ResNet-18 weights for visual feature extraction and custom convolutional layers for point cloud processing.

\subsection{Training and Hyperparameters}
The models were trained for 20 epochs using the Adam optimiser with an initial learning rate of $1 \times 10 ^ {-4}$ and a weight decay of $1 \times 10 ^ {-4}$. To manage the learning dynamics, a ReduceLROnPlateau scheduler was employed, which reduced the learning rate by a factor of $0.2$ if the validation accuracy plateaued for two consecutive epochs. Cross-entropy loss served as the primary objective function for the 40-class classification task.

\subsection{Internal Configuration and Benchmarking}
To isolate the performance contributions of different modules, six distinct configurations were evaluated. These tests focused on the scaling effects of viewpoint count, data augmentation, and regularization strategies. The outcomes of these experiments are tabulated in Table \ref{tab:ablation}

\begin{strip}
\centering
\captionof{table}{Ablation study of the proposed hybrid model under different training configurations.}
\label{tab:ablation}
\begin{tabular}{|c|c|c|c|c|c|c|c|c|}
\hline
\textbf{Config.} & \shortstack{\textbf{No. of}\\\textbf{views}} & \shortstack{\textbf{Data}\\\textbf{Augmentation}} & \shortstack{\textbf{Dropout/}\\\textbf{Regularization}} & \shortstack{\textbf{LR}\\\textbf{Scheduling}} & \shortstack{\textbf{Training}\\\textbf{Accuracy}} & \shortstack{\textbf{Training}\\\textbf{Loss}} & \shortstack{\textbf{Validation}\\\textbf{Accuracy}} & \shortstack{\textbf{Validation}\\\textbf{Loss}} \\
\hline
1 & 6  & No  & No  & No  & 0.9258 & 0.3637 & 0.8861 & 0.4750 \\
\hline
2 & 6  & Yes & No  & No  & 0.9434 & 0.2738 & 0.8740 & 0.4699 \\
\hline
3 & 6  & Yes & Yes & No  & 0.9597 & 0.1986 & 0.8720 & 0.4699 \\
\hline
4 & 12 & No  & No  & No  & 0.9311 & 0.2648 & 0.8975 & 0.3595 \\
\hline
5 & 12 & Yes & No  & Yes & 0.9767 & 0.0972 & 0.9048 & 0.3306 \\
\hline
6 & 12 & Yes & Yes & Yes & 0.9851 & 0.0572 & 0.9105 & 0.3419 \\
\hline
\end{tabular}
\end{strip}

The internal benchmarking reveals a clear correlation between the density of visual information and classification stability. Transitioning from 6 to 12 views consistently improved validation accuracy across all comparable settings. While Configuration 5 achieved high accuracy through LR scheduling, the addition of dropout and weight decay in Configuration 6 resulted in the most stable convergence, yielding a peak validation accuracy of $91.05\%$. This configuration represents the optimal balance of parameters for the hybrid architecture, serving as the basis for the subsequent comparison with baseline models.

\section{Results}
The final performance of the hybrid framework was evaluated on the ModelNet40\cite{modelnet40} test set, comprising $2,468$ instances across 40 object categories. This section provides a comparative analysis against established single-modality baselines, an evaluation of category-specific retrieval performance, and an in-depth analysis of the model's classification errors.

\subsection{Benchmark Comparison}
The hybrid model achieved a peak classification accuracy of $91.05\%$ and a mean Average Precision (mAP) of $91.78\%$. As shown in Table \ref{tab:benchmark}, the integrated approach outperforms both the native PointNet\cite{qi2017pointnet} and the multi-view convolutional neural network (MVCNN)\cite{su2015mvcnn} baselines.\\

This performance gain is attributed to the complementary nature of the dual-stream features. While PointNet excels at capturing global spatial structures, MVCNN provides high-resolution edge details through its multi-view projections. The $1\%$ to $2\%$ improvement in accuracy over the baselines confirms that the 1536-dimensional fused descriptor provides a more robust representation of 3D geometry than either modality alone.

\begin{strip}
\centering
\captionof{table}{Performance comparison of the proposed hybrid model against single-modality baselines on ModelNet40.}
\label{tab:benchmark}
\normalsize
\begin{tabular}{|>{\centering\arraybackslash}m{0.20\textwidth}|>{\centering\arraybackslash}m{0.20\textwidth}|>{\centering\arraybackslash}m{0.20\textwidth}|}
\hline
\textbf{Model} & \shortstack{\textbf{Classification}\\\textbf{Accuracy}} & \shortstack{\textbf{Retrieval}\\\textbf{mAP}} \\
\hline
PointNet (Qi et al.) & $89.20\%$  & - \\
\hline
MVCNN (Su et al.) & $90.10\%$  & $80.20\%$ \\
\hline
Hybrid Model & $91.05\%$ & $91.78\%$ \\
\hline
\end{tabular}
\end{strip}

\begin{strip}
\centering
\includegraphics[width=13cm, height=8.5cm]{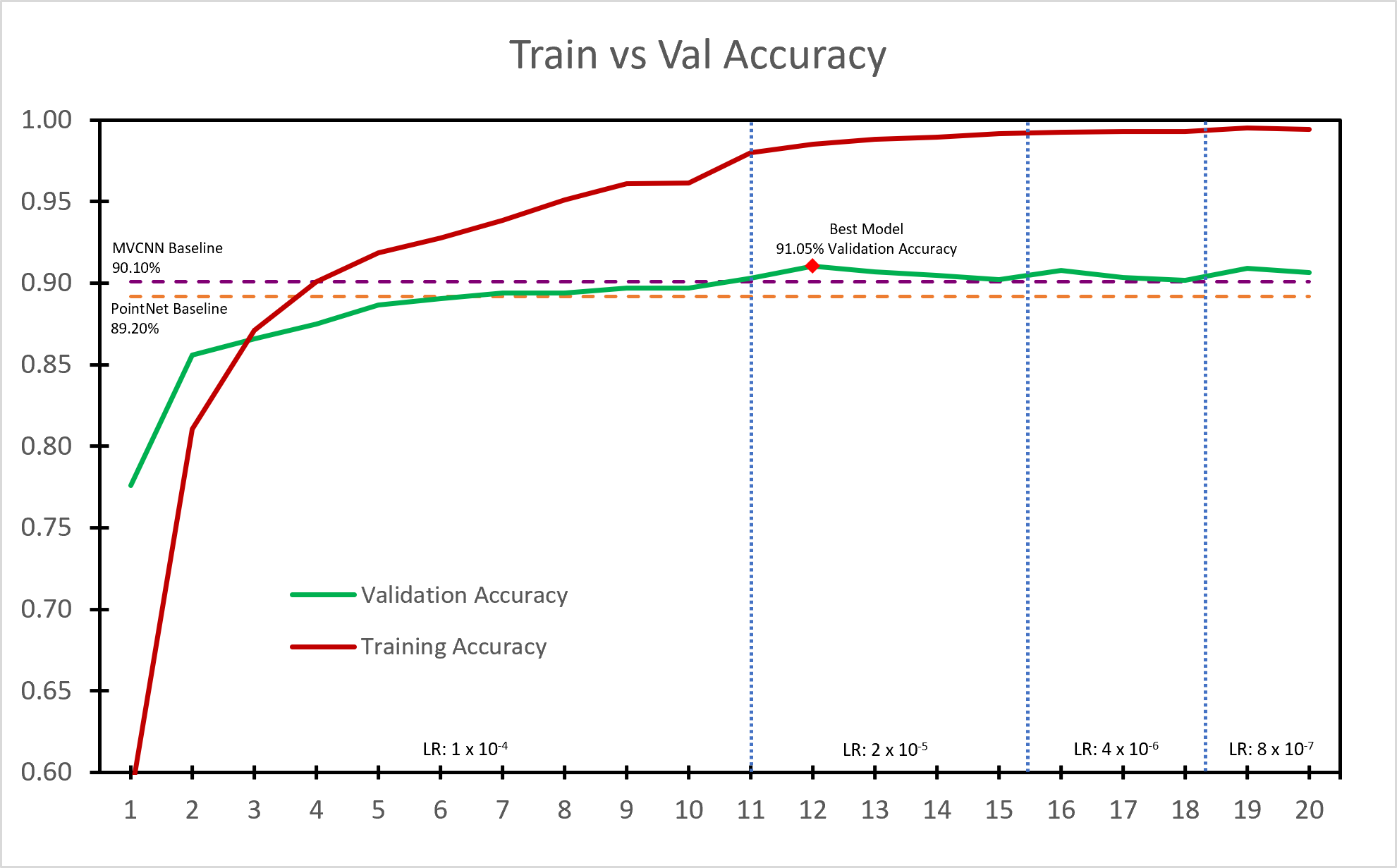}
\captionof{figure}{Training vs Validation Accuracy}
\label{fig:tvacc}
\end{strip}

\begin{strip}
\centering
\includegraphics[width=13cm, height=8.5cm]{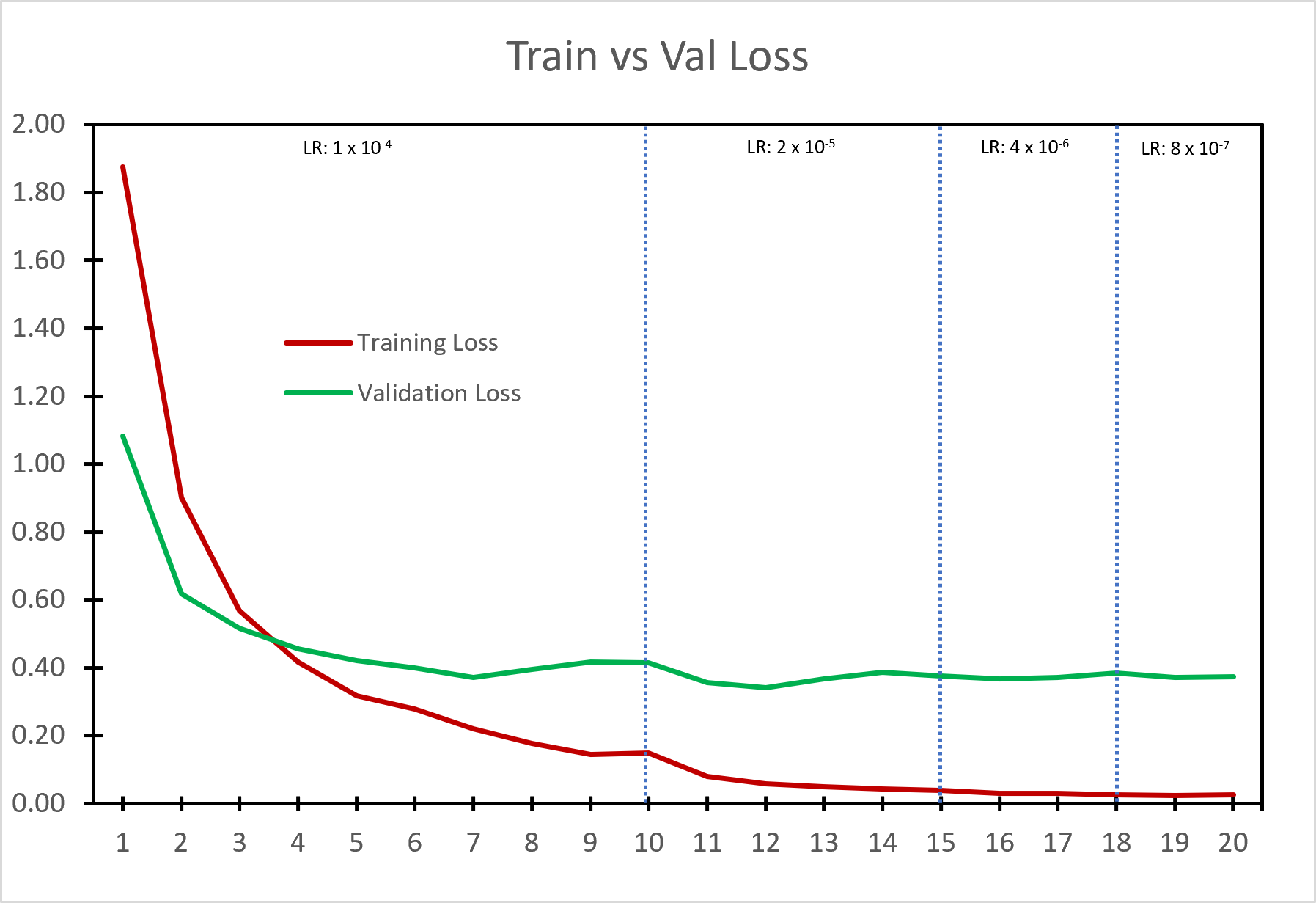}
\captionof{figure}{Training vs Validation Loss}
\label{fig:perclatvloss}
\end{strip}

\subsection{Categorical Performance and mAP}

The model demonstrated exceptional stability in retrieval tasks, with the mAP significantly exceeding the overall accuracy. This indicates that the model is not only correct in its Top-1 predictions but also maintains high confidence in the correct class across its ranked results.\\

Several structurally distinct categories, such as Keyboard, Laptop, and Airplane, achieved perfect or near-perfect Average Precision ($AP = 1.00$). This suggests that objects with unique visual silhouettes and well-defined spatial skeletons are easily distinguished by the hybrid descriptor. Conversely, the model struggled with structurally similar categories. The Flowerpot class yielded the lowest performance ($AP = 0.19$), largely due to its geometric similarity to other silhouettes.

\begin{strip}
\centering
\includegraphics[width=0.75\textwidth]{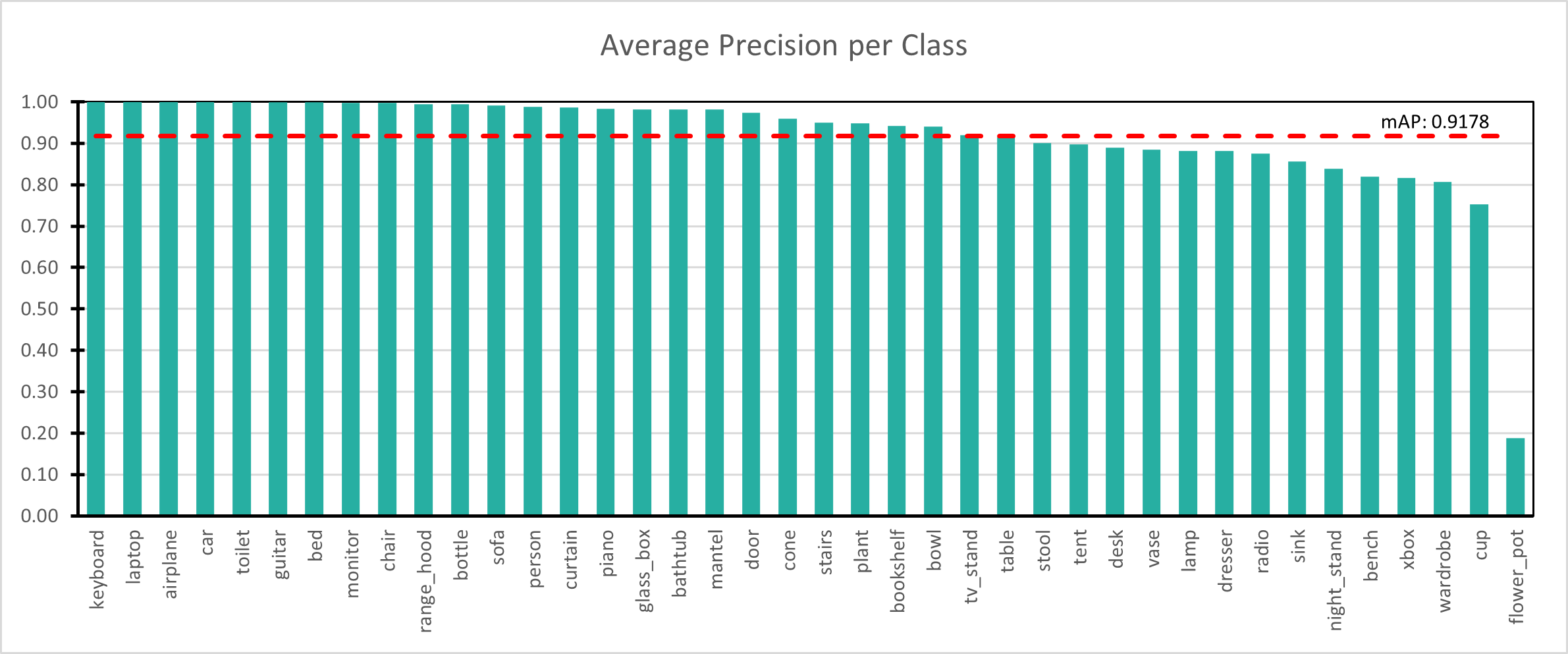}
\captionof{figure}{Average Precision per Class}
\label{fig:perclass}
\end{strip}

\begin{strip}
\centering
\includegraphics[width=0.65\textwidth]{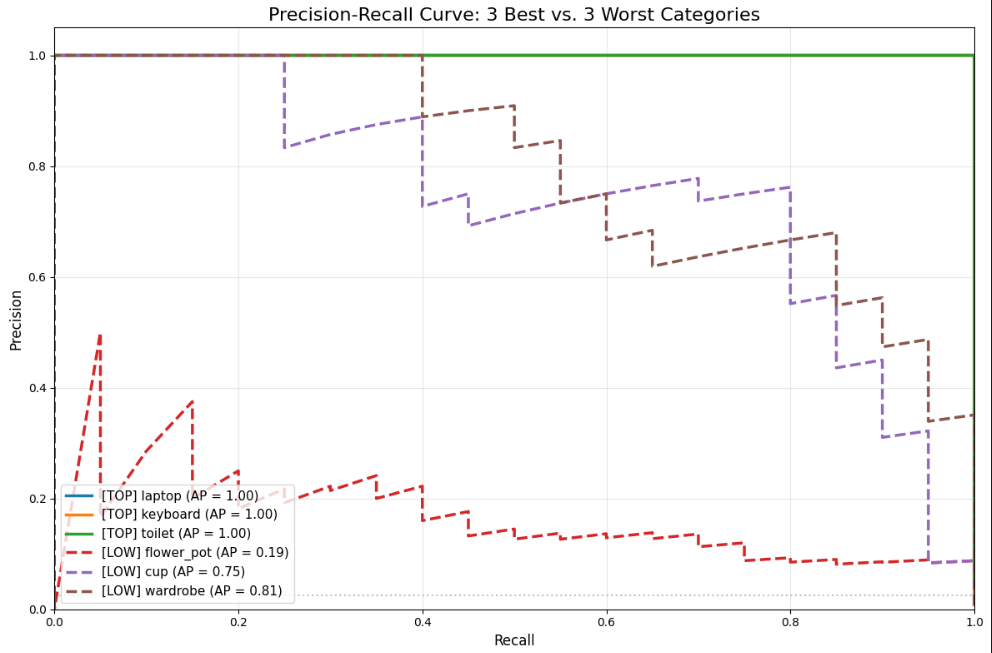}
\captionof{figure}{Precision Recall Curve of Best vs Worst 3 Categories}
\label{fig:prcurve}
\end{strip}

\subsection{Error Analysis}
A detailed review of the model's most frequent errors reveals that misclassifications are primarily caused by semantic and geometric ambiguity between related classes. The most common errors involved confusion between $table$ and $desk$ (13 instances) and between $flowerpot$ and $plant$ (12 instances). These failures highlight a known limitation in 3D recognition: at a resolution of $1,024$ points and 12 fixed views, the features of a desk (a table with drawers) and a standard table can become indistinguishable.

The confusion between $vase$ and $flower\_pot$ is particularly notable in the PointNet literature, which identifies that such distinctions are often ambiguous even for human annotators. Despite these challenges, the hybrid model's ability to maintain over $91\%$ accuracy across a dataset with significant class imbalance, ranging from the $chair$ class (989 samples) to the $bowl$ class (84 samples), demonstrates the superior generalisation capability provided by multi-modal feature fusion.

\begin{figure}[H]
\centering
\includegraphics[width=0.90\columnwidth]{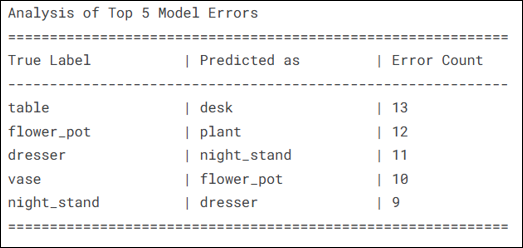}
\caption{Top 5 Model Errors}
\label{fig:top5errors}
\end{figure}

\section{Conclusion}
The classification of 3D objects remains a fundamental challenge in computer vision due to the inherent trade-offs between different data representations. This research successfully addressed the limitations of single-modality systems by developing a hybrid fusion framework that integrates the spatial-geometric precision of point clouds with the visual-textural richness of multi-view projections. By using a late-fusion architecture, the model effectively mitigated the data sparsity issues common in native point sets while overcoming the depth-perception constraints and self-occlusion vulnerabilities associated with 2D silhouettes.\\

The experimental results on the ModelNet40 benchmark confirm the effectiveness of this dual-stream approach, with the final configuration achieving a Top-1 Accuracy of $91.05\%$ and a mean Average Precision (mAP) of $91.78\%$. This performance represents a clear improvement over the established single-modality baselines, such as the original PointNet ($89.2\%$) and MVCNN ($90.1\%$). The high mAP suggests that the unified 1536-dimensional feature descriptor provides a highly stable and discriminative latent representation, allowing for reliable object retrieval even across structurally diverse categories.\\

Although the framework demonstrated robust generalisation, the error analysis identified persistent challenges in distinguishing between geometrically similar classes with overlapping semantic definitions, such as "Table" versus "Desk." These findings suggest that future research should explore more sophisticated fusion mechanisms, such as dynamic attention-based weighting or transformer-based encoders, to further refine the interaction between spatial and visual streams. Nevertheless, this project provides strong empirical evidence that multi-modal integration is a superior paradigm for 3D shape understanding, offering a more resilient solution for applications in autonomous systems and robotics.

\bibliographystyle{IEEEtran}
\bibliography{references}

@inproceedings{kazhdan2003rotation,
  author    = {M. Kazhdan and T. Funkhouser and S. Rusinkiewicz},
  title     = {Rotation Invariant Spherical Harmonic Representation of 3D Shape Descriptors},
  booktitle = {Proceedings of the Eurographics Symposium on Geometry Processing},
  year      = {2003},
  pages     = {156--164}
}

@inproceedings{wu2015shapenets,
  author    = {Zhirong Wu and Shuran Song and Aditya Khosla and Fisher Yu and Linguang Zhang and Xiaoou Tang and Jianxiong Xiao},
  title     = {3D ShapeNets: A Deep Representation for Volumetric Shapes},
  booktitle = {Proceedings of the IEEE Conference on Computer Vision and Pattern Recognition (CVPR)},
  year      = {2015},
  pages     = {1912--1920}
}

@inproceedings{qi2017pointnet,
  author    = {Charles R. Qi and Hao Su and Kaichun Mo and Leonidas J. Guibas},
  title     = {PointNet: Deep Learning on Point Sets for 3D Classification and Segmentation},
  booktitle = {Proceedings of the IEEE Conference on Computer Vision and Pattern Recognition (CVPR)},
  year      = {2017},
  pages     = {652--660}
}

@inproceedings{su2015mvcnn,
  author    = {Hang Su and Subhransu Maji and Evangelos Kalogerakis and Erik Learned-Miller},
  title     = {Multi-view Convolutional Neural Networks for 3D Shape Recognition},
  booktitle = {Proceedings of the IEEE International Conference on Computer Vision (ICCV)},
  year      = {2015},
  pages     = {945--953}
}

@misc{modelnet40,
  author = {Wu, Zhirong and others},
  title = {{ModelNet}: {A} {Large-scale} {3D} {CAD} {Dataset} for {Computer} {Vision}},
  year = {2015},
  url = {https://modelnet.cs.princeton.edu/},
  note = {Accessed: 2026-04-13}
}

@misc{trimesh,
  author = {Dawson-Haggerty, Michael and others},
  title = {Trimesh: {A} {Python} library for loading and using triangular meshes},
  year = {2019},
  url = {https://trimesh.org/},
  note = {Version 3.2.0}
}

@manual{pyrender,
  author = {Matl, Matthew},
  title = {Pyrender: {A} {Python} implementation of {OpenGL} for rendering 3D scenes},
  year = {2019},
  url = {http://pyrender.readthedocs.io/en/latest/},
  note = {Documentation for Pyrender}
}

\end{document}